\documentclass[10pt,a4paper,twocolumn]{article}
\ifdefined\pdfminorversion\pdfminorversion=7\relax\fi
\usepackage[T1]{fontenc}
\usepackage{lmodern}
\usepackage{microtype}
\usepackage[margin=18mm,columnsep=6mm]{geometry}

\usepackage{amsmath,amssymb}
\usepackage{graphicx}
\usepackage{booktabs,multirow,tabularx}
\usepackage{float}
\usepackage[ruled,vlined]{algorithm2e}
\usepackage{stfloats}
\usepackage[table]{xcolor}
\usepackage[font=small,labelfont=bf,skip=6pt]{caption}
\usepackage{titlesec,needspace,multicol}
\usepackage[numbers,sort&compress]{natbib}
\usepackage[nospread]{flushend}

\titleformat*{\section}{\normalfont\Large\bfseries\raggedright}
\titleformat*{\subsection}{\normalfont\large\bfseries\raggedright}
\titleformat*{\subsubsection}{\normalfont\normalsize\bfseries\raggedright}
\titlespacing*{\section}{0pt}{3ex plus .5ex minus .2ex}{1.5ex}
\titlespacing*{\subsection}{0pt}{2.5ex plus .4ex minus .2ex}{1ex}
\titlespacing*{\subsubsection}{0pt}{2ex plus .3ex minus .15ex}{.8ex}

\makeatletter
\def\@textbottom{\vskip\z@ plus 8pt}
\makeatother
\definecolor{linkblue}{HTML}{23466A}
\usepackage[colorlinks,allcolors=linkblue]{hyperref}
\usepackage{orcidlink,marvosym}
\usepackage{etoolbox}

\newcommand{\manuscripttitle}{EGSplat: Multiview Evidence-Guided Optimization for Sparse-View 3D Gaussian Splatting}
\newcommand{\manuscriptkeywords}{3D Gaussian Splatting, Sparse-View Reconstruction, Novel View Synthesis, Multiview Geometry, Evidence-Guided Optimization}
\title{\bfseries\manuscripttitle}
\author{%
  Tanveer Younis\,\orcidlink{0009-0006-2080-4251}
  \qquad Zhanglin Cheng\,\orcidlink{0000-0002-3360-2679}%
  \,\raisebox{0.05ex}{\scriptsize\Letter}\\[0.35em]
  \small Shenzhen VisuCA Key Lab, Shenzhen Institutes of Advanced Technology,\\
  \small Chinese Academy of Sciences, Shenzhen 518055, China\\
  \small University of Chinese Academy of Sciences, Beijing 100049, China\\[0.25em]
  \small \url{https://tanveeryounis.github.io/EGSplat/}%
}
\date{}

\hypersetup{
  pdftitle={\manuscripttitle},
  pdfauthor={Tanveer Younis, Zhanglin Cheng},
  pdfkeywords={\manuscriptkeywords}
}

\makeatletter
\patchcmd{\@maketitle}{\vskip 2em}{\vskip 1em}{}{}
\makeatother
\begin{document}
\AddToHookNext{cmd/@maketitle/after}{\begin{minipage}{\textwidth}
  \captionsetup{type=figure}
  \centering
  \includegraphics[width=\linewidth]{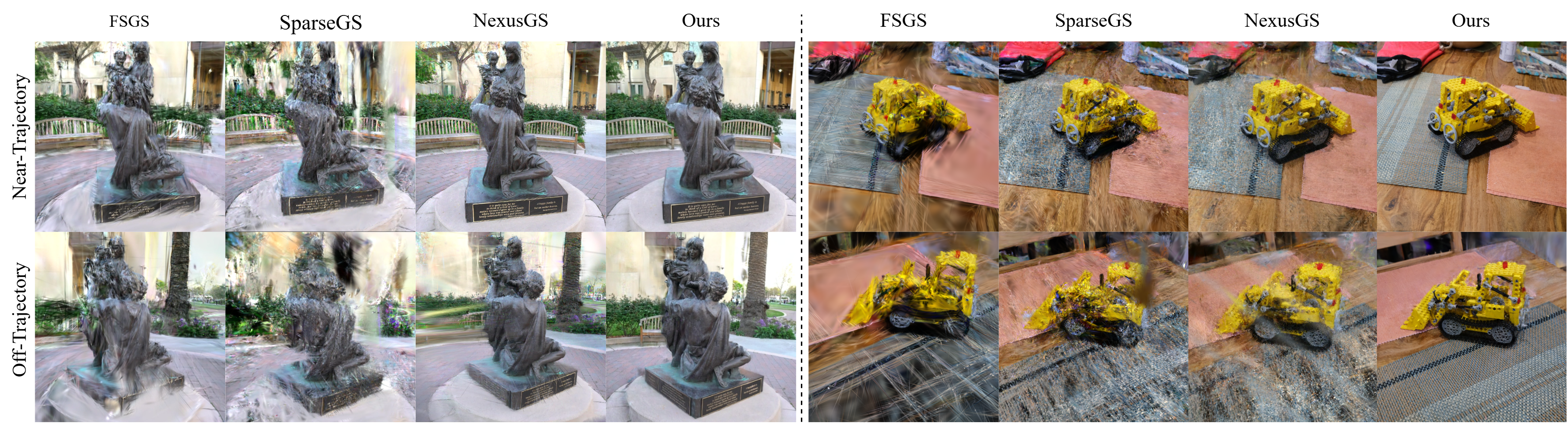}
  \caption{Near-trajectory versus off-trajectory novel views under sparse inputs. Near the training cameras (top), FSGS~\cite{zhu2024fsgs}, SparseGS~\cite{xiong2025sparsegs}, NexusGS~\cite{zheng2025nexusgs}, and EGSplat produce plausible renderings. Under larger viewpoint changes (bottom), the baselines exhibit floaters and billboard-like distortions, while EGSplat shows fewer visible artifacts.}
  \label{fig:teaser}
\end{minipage}\par\smallskip
}
\maketitle

\begingroup
\raggedbottom
\titlespacing*{\section}{0pt}{0pt}{1.5ex}
\begin{abstract}
Sparse-view 3D Gaussian Splatting can fit input images
with primitives that appear plausible near the training
trajectory but produce floaters, billboard-like structures,
and geometric drift under larger viewpoint changes.
We view this instability as an evidence-allocation
problem: standard 3DGS applies uniform geometric update
and densification rules despite differences in multiview
support, particularly when limited parallax leaves primitives
underconstrained. We propose \emph{EGSplat}, which adapts
sparse-view 3DGS optimization to the multiview evidence
available to each primitive. Starting from a sparse-view
geometric scaffold, we compute an \emph{Angular Support Score}
using scaffold-consistent visibility, pairwise parallax,
and baseline-to-depth normalization. 
The resulting coefficient balances post-Adam photometric
geometry updates with scaffold-based positional stabilization,
allowing well-supported primitives to adapt while
constraining weakly supported ones.
This support also gates scale and rotation updates and
guides splitting, cloning, and pruning. 
A final fixed-topology stage attenuates the opacity
of weakly supported primitives using temporally
smoothed support, while appearance parameters
remain adaptive. Experiments on Tanks and Temples, DL3DV-10K, and Mip-NeRF 360
demonstrate improved PSNR, SSIM, and LPIPS over sparse-view
3DGS baselines, with fewer off-trajectory floaters and
billboard-like artifacts.
\par\smallskip
\noindent\begin{minipage}[t]{\linewidth}
\end{minipage}\par
\end{abstract}

\newpage
\section{Introduction}

3D Gaussian Splatting (3DGS) represents scenes with
explicit 3D Gaussian primitives and renders novel views
efficiently through differentiable
rasterization~\cite{kerbl2023gaussian}.
However, under sparse input views, these primitives
can overfit the training images while remaining
poorly constrained in 3D. Such errors may remain hidden near the training cameras but become apparent under larger viewpoint changes as floaters, billboard-like artifacts, background collapse, or geometric drift (Fig.~\ref{fig:teaser}). Existing sparse-view methods address this ambiguity through depth priors~\cite{li2024dngaussian,xiong2025sparsegs,zhu2024fsgs} and cross-view geometric constraints~\cite{jang2025comapgs,zhang2024corgs,zheng2025nexusgs}. Others improve density control and pruning~\cite{fang2024minisplatting,lee2024safeguardgs}, introduce reliability-weighted supervision and guided densification~\cite{ma2026bags,li2026herogs,ren2026fastgs}, or learn per-Gaussian parameter updates~\cite{lei2025leopgs}. Despite these advances, existing methods do not explicitly use primitive-level multiview support as a common signal to regulate both geometric refinement and topology adaptation.

We view this instability as an evidence-allocation problem.
Sparse observations constrain primitives unequally: some
have sufficient angular diversity for reliable geometric
refinement, while others remain ambiguous along viewing
rays. However, standard 3DGS does not account for this
variation in geometric support, applying the same update
and densification rules to all primitives. As a result,
ambiguous photometric gradients may displace weakly
supported primitives, which can then be cloned or split,
turning local geometric errors into persistent artifacts.
This motivates using each primitive's multiview evidence to regulate its geometric freedom.

We propose EGSplat, which uses primitive-level multiview
support to regulate geometric refinement and topology
adaptation during sparse-view 3DGS optimization.
MASt3R~\cite{leroy2024mast3r} provides a geometric scaffold
and camera estimates, which we align in a common coordinate
frame before Gaussian initialization.
We retain the initial Gaussian centers as positional
references. We then compute an \emph{Angular Support Score}
to estimate the relative geometric support available to
each primitive. The score combines scaffold-consistent
visibility, pairwise parallax, and baseline-to-depth
normalization.

EGSplat uses this score through two complementary components.
\emph{Evidence-Conditioned Prior--Data Refinement}
balances photometric geometry updates with scaffold-based
positional stabilization. Well-supported primitives can
adapt more freely, while weakly supported centers remain
closer to their scaffold references. Scale and rotation
updates are also gated, while appearance remains freely
optimized. \emph{Evidence-Guided Topology Adaptation}
uses support to regulate splitting and cloning and combines
support with opacity for pruning. Finally, a fixed-topology
stage attenuates the opacity of persistently weakly
supported primitives using temporally smoothed support.
Together, these mechanisms limit unsupported geometric
changes while preserving flexibility where multiview
evidence is sufficient. Our main contributions are as follows:

\begin{itemize}
    \item We formulate sparse-view 3DGS instability as an
    evidence-allocation problem, showing how uniform
    update and densification rules can amplify errors
    in weakly supported primitives.

    \item We introduce a primitive-level
    \emph{Angular Support Score} that estimates multiview
    geometric support from scaffold-consistent visibility,
    pairwise angular parallax, and baseline-to-depth
    normalization.

    \item We propose an evidence-gated optimization framework
    that regulates geometric refinement, topology adaptation,
    and fixed-topology opacity refinement while keeping
    appearance parameters adaptive.
\end{itemize}

\par\endgroup

\section{Related Work}
\label{sec:related_work}

\noindent\textbf{Geometric initialization.} Classical SfM and MVS methods recover camera poses and scene geometry from multiview observations but become less reliable under sparse overlap~\cite{schonberger2016structure,schonberger2016pixelwise}. Learned reconstruction models, including DuSt3R~\cite{wang2024dust3r}, MASt3R~\cite{leroy2024mast3r}, and VGGT~\cite{wang2025vggt}, estimate geometric information directly from images, facilitating sparse-view initialization in approaches such as InstantSplat~\cite{fan2024instantsplat} and COLMAP-free 3DGS~\cite{liu2024colmapfree}. EGSplat similarly uses MASt3R but retains the aligned scaffold throughout optimization as both a positional reference and a basis for estimating primitive-level multiview support.

\noindent\textbf{Sparse-view neural rendering and 3DGS.}
Sparse observations admit multiple plausible scene explanations, allowing neural representations to overfit training views. NeRF-based approaches address this ambiguity through regularization and depth priors~\cite{mildenhall2020nerf,niemeyer2022regnerf,wang2023sparsenerf}. In 3DGS~\cite{kerbl2023gaussian}, FSGS~\cite{zhu2024fsgs} and DNGaussian~\cite{li2024dngaussian} incorporate depth constraints, while SparseGS~\cite{xiong2025sparsegs} combines depth priors with generative and geometric regularization. CoR-GS~\cite{zhang2024corgs} improves consistency through co-regularization, whereas NexusGS~\cite{zheng2025nexusgs} introduces epipolar depth priors to strengthen sparse-view reconstruction. Other approaches use geometric consistency constraints~\cite{peng2024structure,xu2024mvpgs,jang2025comapgs,chen2025pgsr} or predict Gaussian representations directly from sparse images~\cite{chen2024mvsplat}. Despite these advances, geometric supervision alone does not determine how much freedom each primitive should receive during optimization.

\begin{figure*}[t]
    \centering
    \includegraphics[width=\textwidth]{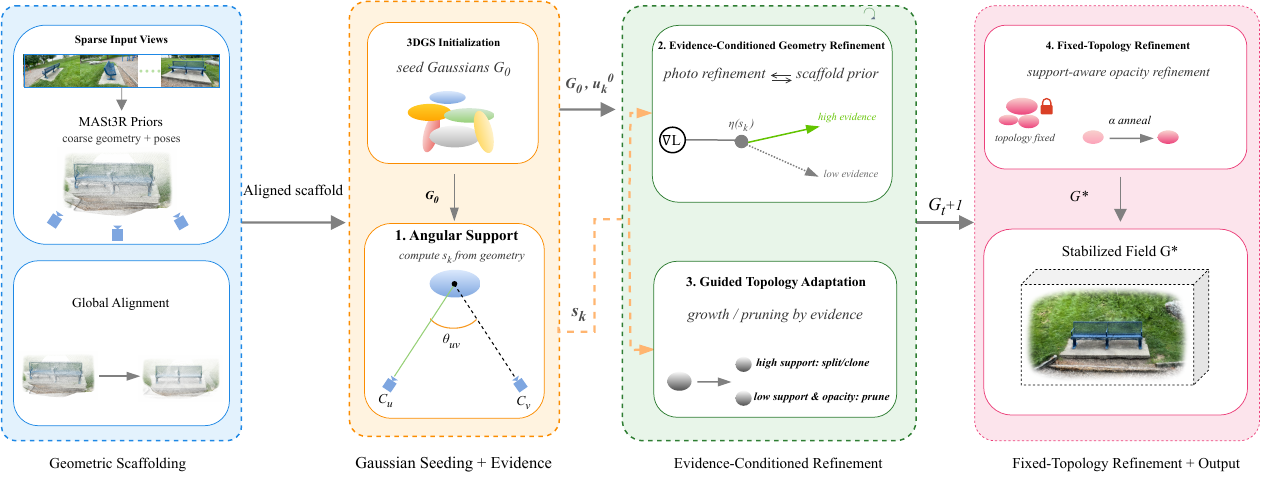}
    \caption{\textbf{Overview of EGSplat.}
    MASt3R provides an aligned geometric scaffold to initialize Gaussians $G_0$. Primitive-level angular support $s_k$ determines the evidence coefficient $\eta_k$, which balances photometric geometry updates with scaffold-based stabilization and regulates topology adaptation. Fixed-topology opacity refinement attenuates persistently weakly supported primitives, producing the final Gaussian field $G^*$.}
    \label{fig:pipeline}
\end{figure*}

\noindent\textbf{Optimization and reliability under sparse views.}
Recent methods address sparse-view instability through adaptive optimization and reliability-aware supervision. LeOp-GS~\cite{lei2025leopgs} learns per-Gaussian updates through a position-aware network, while BA-GS~\cite{ma2026bags} combines Bayesian initialization, Kalman-based refinement, and prior-guided density control. HeroGS~\cite{li2026herogs} introduces hierarchical guidance and co-pruning, ICO-GS~\cite{xiong2026icogs} incorporates geometry-appearance consistency, and DropoutGS~\cite{xu2025dropoutgs} reduces overfitting through stochastic regularization. EGSplat instead estimates an explicit \emph{Angular Support Score} from scaffold-consistent visibility, pairwise parallax, and baseline-to-depth normalization. This signal scales post-Adam photometric geometry updates and balances them against scaffold-based positional stabilization, while leaving appearance optimization unaffected.

\noindent\textbf{Density control and geometric evidence.}
Standard 3DGS relies on image-space positional gradients
for densification~\cite{kerbl2023gaussian}.
Subsequent methods revisit densification criteria
~\cite{ye2024absgs,bulo2024revising},
introduce stochastic density control
~\cite{kheradmand2024mcmc}, or improve Gaussian
allocation and pruning through pixel-aware criteria,
compactness constraints, and budget-aware
refinement~\cite{zhang2024pixelgs,fang2024minisplatting,
lee2024safeguardgs,mallick2024taming}.
GeoTexDensifier~\cite{jiang2026geotexdensifier}
incorporates geometric and texture cues into density
allocation, while FastGS~\cite{ren2026fastgs}
uses multiview consistency to improve density control
and training efficiency. CoRoGS~\cite{ma2026corogs}
models inter-Gaussian context for large-viewpoint-deviation
synthesis. Under sparse supervision, however, large
image-space gradients may indicate either missing
detail or geometric ambiguity. Drawing on classical
multiview triangulation~\cite{hartley2003multiple},
EGSplat uses a common angular-support signal to
regulate splitting, cloning, pruning, and fixed-topology
opacity refinement.

\section{Method}
\label{sec:method}

\subsection{Overview}
\label{sec:overview}

EGSplat regulates sparse-view 3DGS optimization using
primitive-level multiview evidence (Fig.~\ref{fig:pipeline}).
MASt3R~\cite{leroy2024mast3r} provides camera estimates
and a geometric scaffold, which are globally aligned to
initialize the Gaussian set $G_0$. We retain
scaffold-initialized centers as positional references
and use scaffold depths to estimate multiview support.
EGSplat comprises four stages: (1) estimating an
Angular Support Score $s_k$ from scaffold-consistent
visibility, angular parallax, and baseline-to-depth
normalization; (2) balancing post-Adam photometric
geometry updates with scaffold-based stabilization;
(3) guiding splitting, cloning, and pruning through
multiview support; and (4) attenuating persistently
weakly supported primitives during fixed-topology refinement.

\subsection{Primitive-Level Angular Support}
\label{sec:stage2}

We estimate primitive-level geometric support from the
current Gaussian centers, input cameras, and scaffold
depth maps to guide refinement and topology adaptation.

\subsubsection{Scaffold-Consistent Observation.}
Let $G_k$ denote a Gaussian with center $\boldsymbol{\mu}_k$.
For view $v$, let $\pi_v$ denote perspective projection,
$\Omega_v$ the valid image region, $z_{k,v}$ the camera-space
depth of $\boldsymbol{\mu}_k$, and $\tilde{z}_v$ the scaffold
depth map. We define a scaffold-consistent observation indicator as
\begin{equation}
    \mathbb{V}_{geo}(k, v) =
    \mathbf{1}[\pi_v(\mu_k) \in \Omega_v]
    \cdot
    \mathbf{1}[|z_{k,v} -
    \tilde{z}_v(\pi_v(\mu_k))| \le \delta_z],
    \label{eq:vgeo}
\end{equation}
Here, $\delta_z=0.5$ denotes a fixed depth-consistency
tolerance in normalized scene coordinates.
A view provides a scaffold-consistent observation
when the projected center lies within the valid
image region and its camera-space depth agrees
with the scaffold depth within tolerance $\delta_z$.
The scaffold-consistent observing set is
$\mathcal{V}_k=\{v\mid\mathbb{V}_{\mathrm{geo}}(k,v)=1\}$.
Primitives with $|\mathcal{V}_k|<2$ have insufficient
multiview angular support.

\subsubsection{Angular Support Score.}
Scaffold-consistent observations alone do not determine
triangulation strength, which also depends on view
parallax. Motivated by multiview triangulation
reliability~\cite{hartley2003multiple,schonberger2016pixelwise},
we define the raw Angular Support Score $\tilde{s}_k$
by averaging parallax and baseline-to-depth support over valid view
pairs.
\par\noindent If $|\mathcal{V}_k|<2$, we set $\tilde{s}_k=0$. \mbox{Otherwise,}
\begin{equation}
\tilde{s}_k =
\frac{\displaystyle
\sum_{\substack{u,v \in \mathcal{V}_k \\ u \neq v}}
			\underbrace{
				\frac{||C_u-C_v||_2}
				{||\mu_k-C_u||_2+||\mu_k-C_v||_2}
			}_{\text{Baseline-to-depth}}
			\cdot
			\underbrace{\sin(\theta_{uv}^{(k)})}_{\text{Triangulation}}
}{|\mathcal{V}_k|(|\mathcal{V}_k|-1)} .
\label{eq:support_score}
\end{equation}

Here, $C_u$ and $C_v$ are camera centers, and
$\theta_{uv}^{(k)}$ is the angle between their viewing
rays toward $\boldsymbol{\mu}_k$. The baseline-to-depth
factor downweights distant primitives observed from
narrow baselines, while the sine term suppresses
nearly collinear rays. Pairwise averaging avoids
increasing support solely because more views observe
a primitive.

At each support refresh, we normalize the raw scores
over the active Gaussian population:
\begin{equation}
	s_k =
	\frac{\tilde{s}_k-\min_j\tilde{s}_j}
	{\max_j\tilde{s}_j-\min_j\tilde{s}_j+\epsilon_s},
	\label{eq:support_normalization}
\end{equation}
where $\epsilon_s$ ensures numerical stability.
If all raw scores are zero, we set $s_k=0$ for all
active primitives. The normalized score represents relative support among
active primitives and guides geometric refinement,
topology adaptation, and opacity refinement.

\subsubsection{Adaptive Thresholding.}
To accommodate variations in scene geometry and camera
distribution, we compute adaptive thresholds from the
normalized support scores of valid primitives,
$\mathcal{K}_{\mathrm{valid}}
=\{k\mid |\mathcal{V}_k|\geq 2\}$.
We set
$\tau_{\mathrm{low}}
=Q_{20}(\{s_k\}_{k\in\mathcal{K}_{\mathrm{valid}}})$
and
$\tau_{\mathrm{mid}}
=Q_{50}(\{s_k\}_{k\in\mathcal{K}_{\mathrm{valid}}})$,
excluding primitives with fewer than two valid observations,
which retain $s_k=0$. The evidence coefficient is
\begin{equation}
\eta_k =
\operatorname{clamp}\!\left(
\frac{s_k-\tau_{\mathrm{low}}}
{\max(\tau_{\mathrm{mid}}-\tau_{\mathrm{low}},\epsilon_s)},
0,1
\right),
\label{eq:support_gate}
\end{equation}
where $\epsilon_s>0$ prevents division by zero when the
quantiles coincide. If
$\mathcal{K}_{\mathrm{valid}}=\emptyset$, we set
$\tau_{\mathrm{low}}=\tau_{\mathrm{mid}}=0$
and $\eta_k=0$ for all primitives.

The coefficient $\eta_k$ balances photometric refinement
and scaffold-based stabilization according to relative
multiview support. Primitives with stronger support
receive greater photometric freedom, while poorly
supported primitives remain closer to the scaffold.

\subsection{Evidence-Conditioned Prior--Data Refinement}
\label{sec:prior_data_refinement}

Under sparse supervision, low-parallax primitives may
receive ambiguous photometric gradients. We scale their
post-Adam geometric updates by $\eta_k$ and weight
scaffold-based positional stabilization by $1-\eta_k$.
Well-supported primitives thus refine more freely, while
weakly supported centers remain closer to their scaffold
references. This gating applies only to photometric geometry
updates, since limited parallax introduces greater
ambiguity in geometric localization than in observed
appearance. Spherical-harmonic appearance parameters
therefore remain optimized directly from the
photometric objective, preserving radiometric
flexibility without encouraging unsupported geometric
updates. Opacity is regulated separately during
fixed-topology refinement.

\subsubsection{Scaffold Prior and Geometry Updates}
For each scaffold-initialized Gaussian, we retain its initial
center $\boldsymbol{\mu}_k^{0}$ as a positional reference,
with the prior defined as
\begin{equation}
\mathcal{L}_{\mathrm{prior},k}
=
\frac{1}{2}
\left\|
\boldsymbol{\mu}_k-\boldsymbol{\mu}_k^{0}
\right\|_2^2 .
\label{eq:scaffold_prior}
\end{equation}

The prior acts only on the Gaussian center and is
weighted by $1-\eta_k$ during refinement. Newly split
or cloned primitives inherit their parent's scaffold
reference,
$\boldsymbol{\mu}_{\mathrm{child}}^{0}
=\boldsymbol{\mu}_{\mathrm{parent}}^{0}$.
Since densification is restricted to well-supported
primitives ($s_k>\tau_{\mathrm{mid}}$), children initially
receive greater freedom for photometric geometric
refinement. If their support subsequently decreases,
the inherited reference provides a soft positional
anchor, limiting unsupported geometric drift while
preserving evidence-dependent refinement.

Let $\mathcal{L}_{\mathrm{photo}}$ denote the standard 3DGS
photometric objective and
$\Theta_{\mathrm{geo},k}
=\{\boldsymbol{\mu}_k,S_k,q_k\}$
the geometric parameters. We combine photometric updates,
the scaffold prior, and anisotropy regularization as
\begin{equation}
\begin{aligned}
\Theta_{\mathrm{geo},k}^{(t+1)}
\leftarrow\;&
\Theta_{\mathrm{geo},k}^{(t)}
+\eta_k\,
\mathcal{U}_{\mathrm{Adam},t}
\left(
\nabla_{\Theta_{\mathrm{geo},k}}
\mathcal{L}_{\mathrm{photo}}
\right)
\\
&-\mathbf{D}_t
\Big[
\lambda_{\mathrm{prior}}(1-\eta_k)
\nabla_{\Theta_{\mathrm{geo},k}}
\mathcal{L}_{\mathrm{prior},k}
\\
&\hspace{3em}
+\beta
\nabla_{\Theta_{\mathrm{geo},k}}
\mathcal{L}_{\mathrm{reg}}
\Big].
\end{aligned}
\label{eq:update_rule}
\end{equation}
Here, $\mathcal{U}_{\mathrm{Adam},t}$ denotes the signed
Adam update, including its learning rate, computed from
ungated photometric gradients. The diagonal operator
$\mathbf{D}_t$ contains parameter-specific learning rates
for the explicit corrections. The weights
$\lambda_{\mathrm{prior}}$ and $\beta$ control the positional
prior and anisotropy regularizer
(Eq.~\ref{eq:anisotropy}), respectively.

\begin{figure}[tb]
  \centering
  \includegraphics[width=\columnwidth]{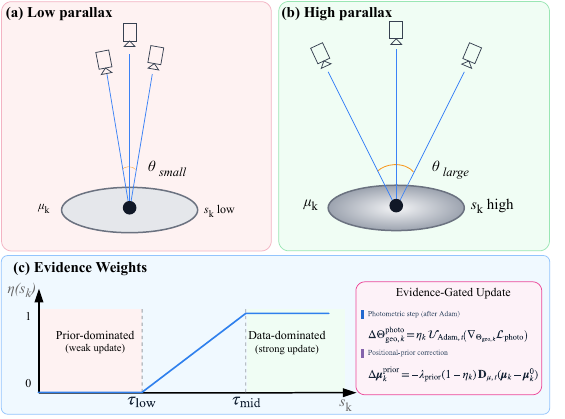}

    \caption{\textbf{Angular support and evidence-conditioned refinement.}
    Top: Wider parallax provides stronger geometric support
    $s_k$. Bottom: The coefficient $\eta_k$ scales post-Adam
    photometric geometry updates, while $1-\eta_k$ weights
    scaffold-based positional stabilization, transitioning
    from prior-dominated to data-driven refinement between
    $\tau_{\mathrm{low}}$ and $\tau_{\mathrm{mid}}$.}

  \label{fig:angular_support}
\end{figure}

Scaling raw gradients before Adam can weaken evidence
attenuation through adaptive moment normalization.
We therefore scale the signed Adam update by
$\eta_k$, preserving direct control over photometric
geometric displacements, while $1-\eta_k$ weights
the scaffold correction. The prior and anisotropy
corrections are evaluated at the current parameters
and applied outside Adam. The positional prior acts only on Gaussian centers,
while anisotropy regularization acts only on scales.
Photometric updates to centers, scales, and rotations
are gated by $\eta_k$, whereas the anisotropy
correction remains ungated.
Appearance updates are unchanged
(Fig.~\ref{fig:angular_support}).

We refresh support every $T_{\mathrm{supp}}=500$
iterations using current Gaussian centers, fixed
input cameras, and scaffold depths, allowing support
estimates to adapt as the Gaussian geometry evolves. Scores are
normalized over active primitives, and thresholds
are recomputed over $\mathcal{K}_{\mathrm{valid}}$.
Values remain cached between refreshes, while newly
split or cloned primitives inherit their parent's
support score and evidence coefficient until the
next refresh.

\subsubsection{Anisotropy Regularization}
Following PhysGaussian~\cite{xie2024physgaussian},
we regularize excessive Gaussian anisotropy by
penalizing scale aspect ratios above a threshold
$\kappa$:

\begin{equation}
    \mathcal{L}_{reg} = \mathcal{L}_{ani} = \sum_{k} \max\left(0, \frac{\max(S_{k})}{\min(S_{k})} - \kappa \right),
    \label{eq:anisotropy}
\end{equation}
where $S_k\in\mathbb{R}^3$ contains the Gaussian scale
components, and $\kappa$ determines the maximum
unpenalized aspect ratio.

\subsection{Evidence-Guided Topology Adaptation}
\label{sec:stage4}

Standard 3DGS uses view-space positional gradients to
guide densification. Under sparse supervision, however,
large gradients may reflect either missing detail or
geometric ambiguity. We therefore use multiview support
to regulate primitive growth and removal.

\subsubsection{Support-Aware Densification.}
A primitive $G_k$ is eligible for splitting or cloning
only when both the gradient and support criteria are met:
\begin{equation}
    \left(
    \|\nabla^{(k)}_{\mu}\|_2 > \tau_{\mathrm{grad}}
    \right)
    \land
    \left(
    s_k > \tau_{\mathrm{mid}}
    \right),
\label{eq:densify}
\end{equation}
where $\|\nabla^{(k)}_{\mu}\|_2$ is the accumulated
view-space positional-gradient statistic, and
$\tau_{\mathrm{grad}}$ is the standard 3DGS densification
threshold. This restricts splitting and cloning to primitives
with above-median multiview support.

\subsubsection{Support-Based Pruning}
We conservatively prune primitives only when both
opacity and geometric support are low:
\begin{equation}
    \left(\alpha_k < \tau_{\alpha}\right)
    \land
    \left(s_k \leq \tau_{\mathrm{low}}\right),
\end{equation}
where $\alpha_k$ denotes primitive opacity and
$\tau_{\alpha}=0.02$. The joint criterion protects
opaque primitives with weak angular support, while
the non-strict threshold allows zero-support,
low-opacity primitives to be pruned even when
$\tau_{\mathrm{low}}=0$. Remaining weakly supported
primitives undergo opacity attenuation during
fixed-topology refinement.

\subsection{Fixed-Topology Refinement}
\label{sec:refinement}

We maintain an exponential moving average (EMA)
$\bar{s}_k$ of support throughout training.
Initialized as $\bar{s}_k^{0}=s_k^{0}$, it is
updated at each support refresh:
\begin{equation}
	\bar{s}_k^{t}
	=
	\rho_{\mathrm{EMA}}\bar{s}_k^{t-1}
	+
	(1-\rho_{\mathrm{EMA}})s_k^{t},
	\label{eq:ema_support}
\end{equation}

Here, $\rho_{\mathrm{EMA}}=0.9$ controls
temporal smoothing of the support estimates. At iteration
$T-T_{\mathrm{refine}}=27{,}000$, we disable
splitting, cloning, and pruning while continuing
Gaussian parameter optimization. During this final
stage, opacity is attenuated after each support
refresh using the smoothed score:

\begin{equation}
	\alpha_k
	\leftarrow
	\alpha_k
	\cdot
	\left(
	\epsilon_{\alpha}
	+
	(1-\epsilon_{\alpha})\bar{s}_k
	\right)^{\gamma_{\alpha}},
	\label{eq:opacity_anneal}
\end{equation}

where $\epsilon_\alpha=0.1$ ensures a strictly positive
multiplicative factor at each support refresh, and
$\gamma_\alpha=2$ controls attenuation strength.
Repeated attenuation can substantially suppress
persistently weakly supported primitives without
explicitly removing them from the Gaussian set.

\section{Experiments}
\label{sec:experiments}
\begin{table*}[htbp]
	\centering
	\caption{Quantitative comparison under dataset-specific sparse-view
		settings: Tanks and Temples with 4 input views, DL3DV-10K with 8 input
		views, and Mip-NeRF 360 with 12 input views. Best, second-best, and
		third-best results are highlighted in red, orange, and yellow,
		respectively.}
	\label{tab:quantitative_main}
	\small
	\resizebox{\textwidth}{!}{%
		\begin{tabular}{l|ccc|ccc|ccc}
			\hline
			\textbf{Method} & \multicolumn{3}{c|}{\textbf{Tanks \& Temples (4 Views)}} & \multicolumn{3}{c|}{\textbf{DL3DV-10K (8 Views)}} & \multicolumn{3}{c}{\textbf{Mip-NeRF 360 (12 Views)}} \\
			\hline
			& \textbf{PSNR$\uparrow$} & \textbf{SSIM$\uparrow$} & \textbf{LPIPS$\downarrow$} &
			\textbf{PSNR$\uparrow$} & \textbf{SSIM$\uparrow$} & \textbf{LPIPS$\downarrow$} &
			\textbf{PSNR$\uparrow$} & \textbf{SSIM$\uparrow$} & \textbf{LPIPS$\downarrow$} \\
			\hline
			3DGS~\cite{kerbl2023gaussian}
			& 14.18 & 0.628 & 0.301
			& 16.54 & 0.465 & 0.462
			& 18.13 & 0.458 & 0.430 \\

			FSGS~\cite{zhu2024fsgs}
			& 18.36 & 0.707 & 0.232
			& 18.44 & 0.540 & \cellcolor{orange!30}0.311
			& 18.15 & 0.504 & 0.485 \\

			DNGaussian~\cite{li2024dngaussian}
			& \cellcolor{yellow!30}18.91 & 0.790 & \cellcolor{yellow!30}0.176
			& 17.13 & 0.481 & 0.492
			& 18.28 & 0.512 & 0.509 \\

			CoR-GS~\cite{zhang2024corgs}
			& 18.74 & 0.798 & 0.181
			& 19.42 & 0.586 & 0.358
			& 18.46 & 0.531 & 0.412 \\

			NexusGS~\cite{zheng2025nexusgs}
			& \cellcolor{orange!30}19.43 & \cellcolor{yellow!30}0.819 & \cellcolor{orange!30}0.163
			& \cellcolor{yellow!30}20.27 & \cellcolor{yellow!30}0.631 & \cellcolor{yellow!30}0.319
			& \cellcolor{yellow!30}19.21 & \cellcolor{yellow!30}0.564 & \cellcolor{orange!30}0.352 \\

			SparseGS~\cite{xiong2025sparsegs}
			& 18.89 & \cellcolor{orange!30}0.834 & 0.178
			& \cellcolor{orange!30}20.81 & \cellcolor{orange!30}0.653 & 0.423
			& \cellcolor{orange!30}19.37 & \cellcolor{orange!30}0.577 & \cellcolor{yellow!30}0.398 \\

			\hline
			\textbf{Ours}
			& \cellcolor{red!30}\textbf{19.85} & \cellcolor{red!30}\textbf{0.865} & \cellcolor{red!30}\textbf{0.155}
			& \cellcolor{red!30}\textbf{22.44} & \cellcolor{red!30}\textbf{0.721} & \cellcolor{red!30}\textbf{0.263}
			& \cellcolor{red!30}\textbf{20.42} & \cellcolor{red!30}\textbf{0.752} & \cellcolor{red!30}\textbf{0.258} \\

			\hline
		\end{tabular}%
	}
\end{table*}

\subsection{Experimental Setup}

\subsubsection{Datasets and Evaluation Protocol}
We evaluate Tanks and Temples, DL3DV-10K, and Mip-NeRF~360 with 4, 8, and 12 input views, respectively. For each sequence, we select $N$ views uniformly from $T$ ordered frames at intervals of $\lfloor T/N\rfloor$, starting with the first frame; the remaining frames are held out for evaluation. All controlled re-runs share the input views, camera poses, image resolutions, test frames, and 30,000-iteration training budget.

\subsubsection{Evaluation Metrics}

We report PSNR, SSIM, and LPIPS on held-out images with ground truth.
For viewpoint analysis, the angle uses the directions from the scene
center to the cameras.

All methods are evaluated from the same camera poses. Let
$\mathbf{o}$ denote the scene center, defined as the coordinate-wise
median of the aligned MASt3R scaffold points. For an evaluation camera
with center $\mathbf{C}_e$, we define its angular deviation from the
training trajectory as
\begin{equation}
\Delta(\mathbf{C}_e)=
\min_{\mathbf{C}_i\in\mathcal{C}_{\mathrm{train}}}
\arccos\!\left(
\frac{(\mathbf{C}_e-\mathbf{o})^\top(\mathbf{C}_i-\mathbf{o})}
{\|\mathbf{C}_e-\mathbf{o}\|_2\|\mathbf{C}_i-\mathbf{o}\|_2}
\right).
\label{eq:view_deviation}
\end{equation}
Views with $\Delta\leq15^\circ$ are classified as near-trajectory,
whereas views with $\Delta>15^\circ$ are classified as off-trajectory.

\subsubsection{Comparison Methods}
We compare against vanilla 3DGS~\cite{kerbl2023gaussian} and five sparse-view methods: FSGS~\cite{zhu2024fsgs}, DNGaussian~\cite{li2024dngaussian}, SparseGS~\cite{xiong2025sparsegs}, CoR-GS~\cite{zhang2024corgs}, and NexusGS~\cite{zheng2025nexusgs}. For the main comparison, all methods start from the same MASt3R scaffold and point count. Each baseline retains its original losses, regularization, and density-control rules. EGSplat additionally retains scaffold centers as positional references and uses multiview support to regulate geometry and topology. 
Recent methods such BA-GS~\cite{ma2026bags} and HeroGS~\cite{li2026herogs}
address related challenges through Bayesian filtering
and hierarchical guidance, respectively. However, their reported protocols differ from ours, and official implementations were unavailable for controlled comparisons at the time of our experiments.

\begin{figure*}[htbp]
  \centering
  \includegraphics[width=\textwidth]{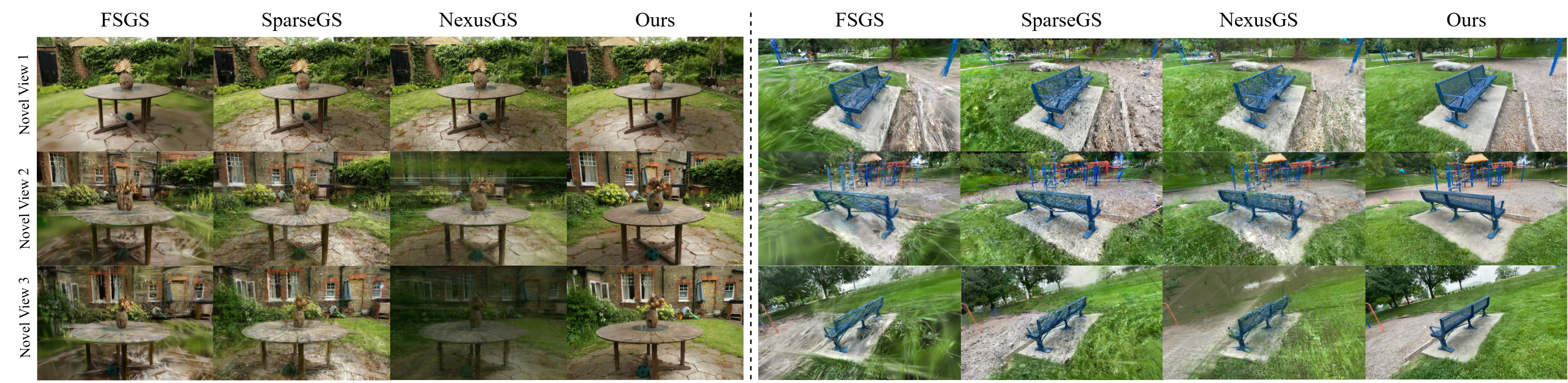}

\caption{\textbf{Qualitative stability under increasing viewpoint deviation.}
Results on Mip-NeRF~360 and DL3DV-10K with progressively larger
viewpoint deviations (top to bottom). FSGS~\cite{zhu2024fsgs},
SparseGS~\cite{xiong2025sparsegs}, and
NexusGS~\cite{zheng2025nexusgs} exhibit background collapse
or billboard-like distortions, while EGSplat maintains
more coherent structures with fewer visible artifacts.}

\label{fig:garden}
\end{figure*}

\subsection{Implementation Details}
\label{implementation}

We implement EGSplat in PyTorch~\cite{paszke2019pytorch} on the official
3DGS codebase and train for 30,000 iterations on an RTX~4090. For the
MASt3R scaffold, we retain points at a confidence threshold of
$\tau_{\mathrm{conf}}=0.6$ and estimate a $\mathrm{Sim}(3)$ alignment
by Procrustes analysis on the confident points. The depth-consistency
tolerance is $\delta_z=0.5$ in normalized scene coordinates.
Each primitive retains its initial aligned center as the positional
reference inherited by its descendants (Sec.~\ref{sec:prior_data_refinement}).

We use $\lambda_{\mathrm{prior}}=0.1$, $\beta=0.1$, and $\kappa=4.0$.
Support is refreshed every 500 iterations. The 20th and 50th percentiles
are computed over the valid primitives at each refresh. Topology updates
are scheduled every 100 iterations before the fixed-topology stage.
Algorithm~\ref{alg:optimization} gives the order of operations, including
the transition at iteration 27,000 and opacity attenuation on support refreshes.

\subsection{Results and Analysis}
\label{sec:results_analysis}

\subsubsection{Quantitative Comparison}

Table~\ref{tab:quantitative_main} shows that EGSplat achieves
the best PSNR, SSIM, and LPIPS across all three benchmarks.
Compared with the strongest PSNR baselines, EGSplat improves
PSNR by $0.42$~dB over NexusGS on Tanks and Temples,
$1.63$~dB over SparseGS on DL3DV-10K, and $1.05$~dB
over SparseGS on Mip-NeRF 360. These gains demonstrate
improved reconstruction quality under sparse supervision.

\subsubsection{Qualitative Comparison}
\begin{figure*}[htbp]
   \centering
   \includegraphics[width=\textwidth]{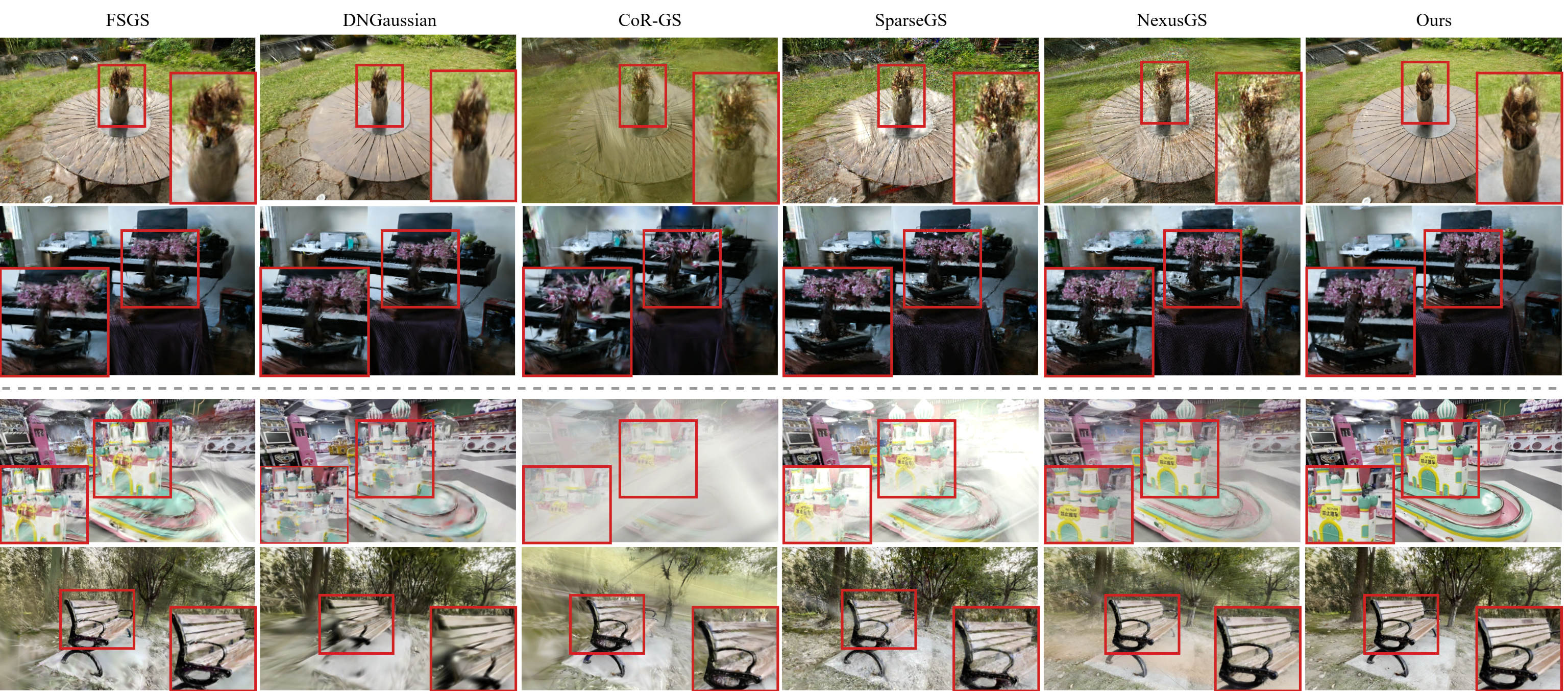}

\caption{\textbf{Off-trajectory qualitative comparison.}
Results on Mip-NeRF~360 (top two rows, 12 views) and
DL3DV-10K (bottom two rows, 8 views).
FSGS~\cite{zhu2024fsgs} and SparseGS~\cite{xiong2025sparsegs}
exhibit floaters or surface stretching, while
CoR-GS~\cite{zhang2024corgs} and NexusGS~\cite{zheng2025nexusgs}
show background artifacts, color bleeding, or residual blur.
EGSplat exhibits fewer visible distortions in the examples shown.}

   \label{fig:unified_qualitative_1}
 \end{figure*}

Near the training cameras, baseline methods produce
plausible renderings, but artifacts emerge under larger
viewpoint changes (Fig.~\ref{fig:teaser}).
These distortions become more pronounced as viewpoint
deviation increases (Fig.~\ref{fig:garden}).
FSGS~\cite{zhu2024fsgs} and
SparseGS~\cite{xiong2025sparsegs} exhibit floaters
and surface stretching, while
CoR-GS~\cite{zhang2024corgs} and
NexusGS~\cite{zheng2025nexusgs} show background
artifacts or localized blur
(Fig.~\ref{fig:unified_qualitative_1}).
RGB and depth comparisons further show that EGSplat
produces cleaner depth discontinuities and more
coherent renderings under viewpoint changes
(Fig.~\ref{fig:depth_comparison}).

\subsubsection{Viewpoint-Deviation Analysis}
\begin{figure*}[!t]
  \begin{minipage}[t]{\columnwidth}
    \vspace{0pt}
    \captionsetup{type=figure}
    \centering
    \includegraphics[width=\columnwidth]{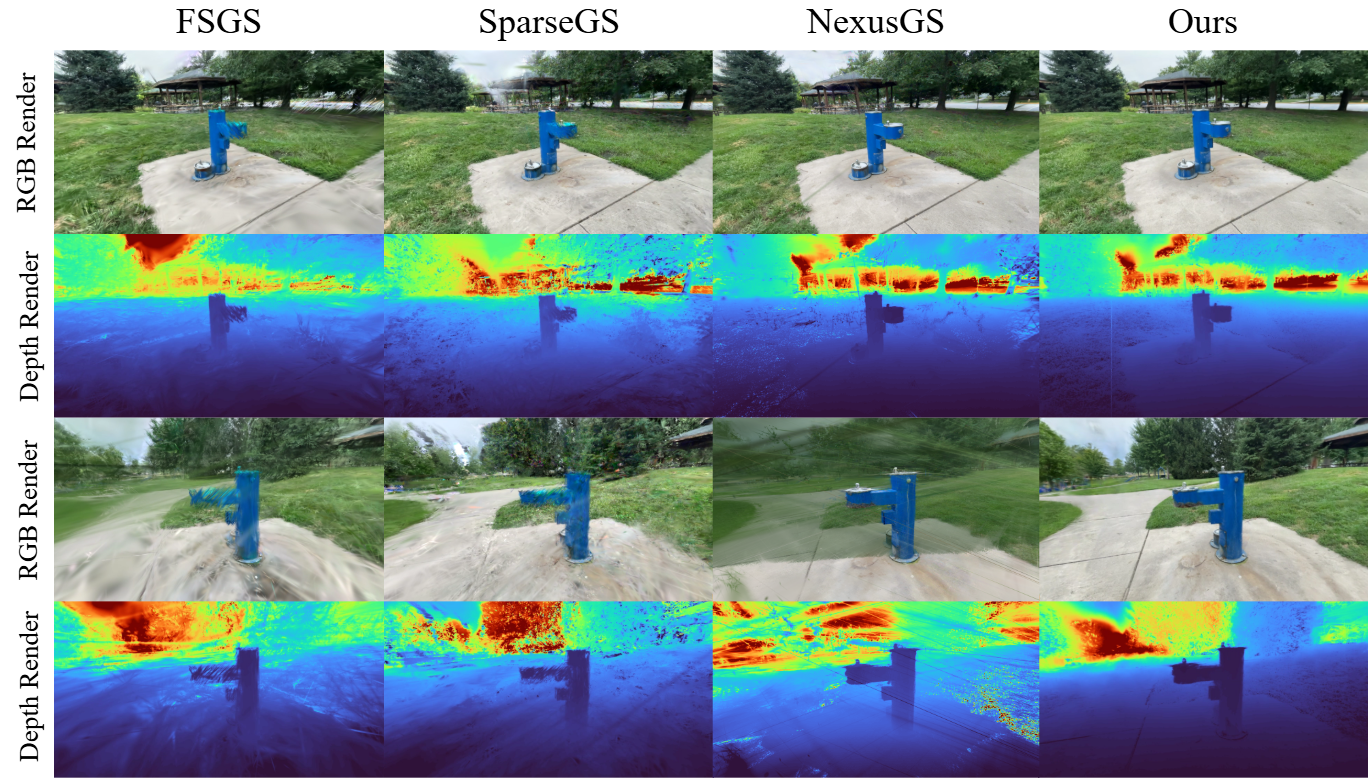}
    \caption{\textbf{RGB and depth comparison on DL3DV-10K.}
    FSGS~\cite{zhu2024fsgs}, SparseGS~\cite{xiong2025sparsegs},
    and NexusGS~\cite{zheng2025nexusgs} produce plausible RGB
    renderings but exhibit floating artifacts and blurred depth
    boundaries under viewpoint deviation. EGSplat yields cleaner
    depth maps with sharper discontinuities and fewer floaters.}
    \label{fig:depth_comparison}
  \end{minipage}\hfill
  \begin{minipage}[t]{\columnwidth}
    \vspace{0pt}
    \captionsetup{type=figure}
    \centering
    \includegraphics[width=\columnwidth]{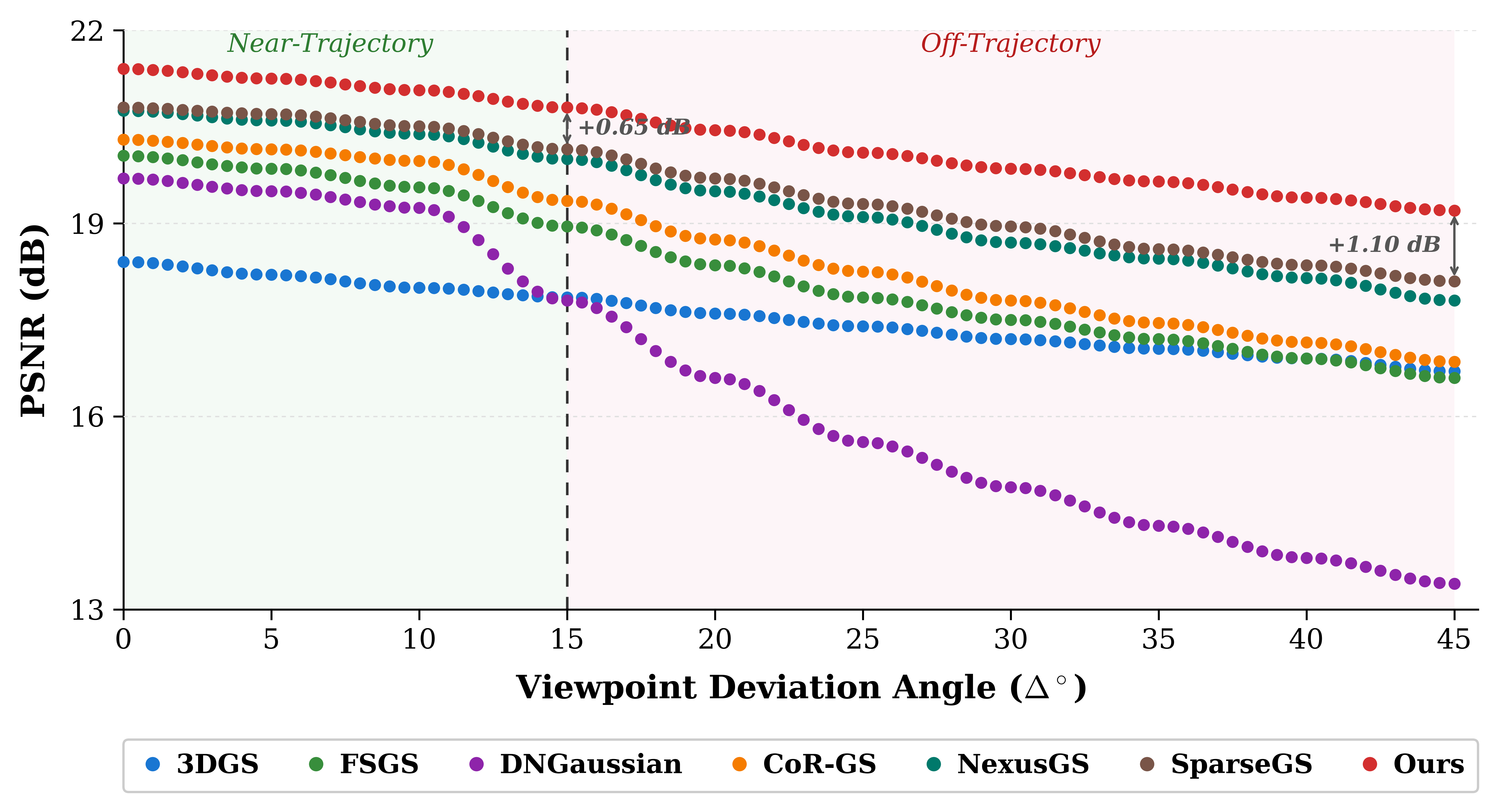}
    \caption{\textbf{Viewpoint-deviation degradation analysis on Mip-NeRF 360.}
    PSNR versus angular deviation $\Delta^\circ$ from the nearest
    training view. The dashed line marks the $15^\circ$
    near/off-trajectory threshold. EGSplat maintains higher
    PSNR with a more gradual decline as viewpoint deviation increases.}
    \label{fig:degradation_curve}
  \end{minipage}
\end{figure*}

Figure~\ref{fig:degradation_curve} shows that PSNR
decreases for all methods as angular deviation from
the nearest training view increases. Beyond the
$15^\circ$ off-trajectory threshold, EGSplat maintains
higher PSNR with a more gradual decline than the
baselines. Figure~\ref{fig:garden} further illustrates
this trend: as viewpoint deviation increases, baseline
methods develop geometric distortions, while EGSplat
better preserves scene structure.

For Fig.~\ref{fig:degradation_curve},
we use held-out views from the evaluated Mip-NeRF~360 scenes
(Garden, Kitchen, and Bonsai), for which ground-truth images
are available. The views are grouped into $5^\circ$
angular-deviation bins. PSNR is first averaged within each
scene and bin, then averaged across scenes to prevent scenes
with more held-out views from dominating the result.
For visualization, the resulting bin averages are interpolated
onto a finer angular grid to produce smooth curves.

\subsection{Ablation Studies}
\label{sec:ablation}

\subsubsection{Component Ablation}
\begin{table}[!tbp]
\centering

\caption{\textbf{Component and scaffold ablations.}
Results on Mip-NeRF~360 with 12 input views.
Component ablations use DuSt3R initialization, while
scaffold ablations compare COLMAP, DuSt3R, and MASt3R
using the full method.}

\label{tab:combined_ablation}

\small
\setlength{\tabcolsep}{2.75pt}
\renewcommand{\arraystretch}{1.08}

\begin{tabularx}{\columnwidth}{@{}>{\raggedright\arraybackslash\hangindent=1em\relax}Xrrr@{}}
\toprule
Configuration
& PSNR$\uparrow$
& SSIM$\uparrow$
& LPIPS$\downarrow$ \\
\midrule

\multicolumn{4}{@{}>{\raggedright\arraybackslash}p{\columnwidth}@{}}{\textbf{(a) Sequential component ablation
(DuSt3R initialization)}} \\
\addlinespace[2pt]

DuSt3R + vanilla 3DGS
& 18.11
& 0.514
& 0.497 \\

\quad + Base optimization components
& 18.54
& 0.548
& 0.455 \\

\quad + Evidence-conditioned geometry
& 19.33
& 0.639
& 0.360 \\

\quad + Support-aware densification
& 19.68
& 0.688
& 0.320 \\

\quad + Support-based pruning
& 19.91
& 0.712
& 0.295 \\

\rowcolor{gray!12}
\textbf{\quad + Opacity refinement (Full)}
& $\mathbf{20.17}$
& $\mathbf{0.739}$
& $\mathbf{0.273}$ \\

\midrule

\multicolumn{4}{@{}>{\raggedright\arraybackslash}p{\columnwidth}@{}}{\textbf{(b) Scaffold ablation
(Full method)}} \\
\addlinespace[2pt]

COLMAP
& 19.63
& 0.701
& 0.305 \\

DuSt3R
& 20.17
& 0.739
& 0.273 \\

\rowcolor{gray!12}
\textbf{MASt3R}
& $\mathbf{20.42}$
& $\mathbf{0.752}$
& $\mathbf{0.258}$ \\

\bottomrule
\end{tabularx}
\end{table}

Table~\ref{tab:combined_ablation} evaluates the contribution
of each component on Mip-NeRF~360 with 12 input views.
Starting from DuSt3R-initialized vanilla 3DGS (18.11~dB
PSNR), adding the base optimization components, specifically
anisotropy regularization ($\beta=0.1, \kappa=4.0$) and
our sparse-view optimization schedule while retaining standard
3DGS density control, increases PSNR to 18.54~dB.
Adding evidence-conditioned prior--data refinement yields
the largest incremental gain, \mbox{reaching} 19.33~dB.
Support-aware densification and pruning further improve
PSNR to 19.68 and 19.91~dB, respectively, while
fixed-topology opacity refinement raises it to 20.17~dB
(0.739 SSIM, 0.273 LPIPS).
Figure~\ref{fig:ablation_qual} in Appendix~\ref{supp:ablations} shows the qualitative component ablation.
Controlled spatial evidence-assignment ablations assess the importance of
primitive-specific support. With 12 input views on Mip-NeRF~360, the
aligned gates yield higher PSNR than the uniform or shuffled controls
(Appendix~\ref{supp:gate_controls}, Table~\ref{tab:causality_ablation}).

\begin{table}[!htbp]
\centering
\caption{\textbf{Effect of gating stage and positional prior.}
Comparison of pre-Adam gradient gating and post-Adam
update gating on Mip-NeRF~360 (12 views, DuSt3R scaffold).}
\label{tab:disentangle_ablation}
\small
\setlength{\tabcolsep}{4pt}
\resizebox{\columnwidth}{!}{%
\begin{tabular}{@{}lcccc@{}}
\toprule
\textbf{Configuration} &
\textbf{Prior} &
\textbf{PSNR}$\uparrow$ &
\textbf{SSIM}$\uparrow$ &
\textbf{LPIPS}$\downarrow$ \\
\midrule
Base Optimization
& $\times$ & 18.54 & 0.548 & 0.455 \\

Positional Prior Only
& $\checkmark$ & 18.88 & 0.592 & 0.408 \\

Pre-Adam Gating Only
& $\times$ & 18.68 & 0.565 & 0.432 \\

Post-Adam Gating Only
& $\times$ & 18.96 & 0.607 & 0.389 \\

Prior + Pre-Adam Gating
& $\checkmark$ & 19.04 & 0.609 & 0.387 \\

\rowcolor{gray!12}
\textbf{Prior + Post-Adam }
& $\checkmark$
& \textbf{19.33}
& \textbf{0.639}
& \textbf{0.360} \\
\bottomrule
\end{tabular}%
}
\end{table}

\subsubsection{Prior--Gate Interaction and Score Design}
We isolate the complementary effects of scaffold-based
stabilization and evidence gating on Mip-NeRF~360
(12 views, DuSt3R initialization) in
Table~\ref{tab:disentangle_ablation}. All configurations
in this study build on the 18.54~dB Base Optimization
setup from Table~\ref{tab:combined_ablation}(a) and keep
support-aware densification, support-based pruning, and
fixed-topology opacity refinement disabled (using standard
3DGS density control instead). Starting from Base
Optimization (18.54~dB), enabling the positional prior
alone improves PSNR to 18.88~dB, while post-Adam gating
alone achieves 18.96~dB. Combining both reaches 19.33~dB,
a gain of 0.79~dB over the base configuration. With the
positional prior enabled, post-Adam gating outperforms
pre-Adam gating by 0.29~dB.
Additional 4- and 8-view factorial results and separate 12-view
score-design controls are given in Table~\ref{tab:supp_factorial_score}.
The~12-view variants remove the baseline-to-depth factor, use $\kappa=1$,
or extend gating to appearance.

\subsection{Computational Efficiency}
\label{sec:efficiency}
We measure optimization time, final
Gaussian count, and peak GPU memory for vanilla 3DGS and EGSplat with shared MASt3R
initialization on Mip-NeRF~360. The measurements cover Garden, Kitchen,
and Bonsai with three seeds and a 30,000-iteration budget on an RTX~4090.
With four views, the mean optimization time increases from 7\,min 54\,s
to 10\,min 33\,s (33.4\%), while the count falls from 1,399k to 1,139k
and peak memory from 6,876 to 5,649\,MiB. With eight views, time
increases from 11\,min 39\,s to 16\,min 23\,s (40.6\%), count falls
from 1,580k to 1,240k, and peak memory from 7,589 to 6,456\,MiB.
The support state and scaffold references are discarded after training.

\subsection{Robustness Analysis}
Since EGSplat relies on geometric initialization and
multiview support, we examine its robustness to scaffold
quality, geometric perturbations, and camera distribution.
EGSplat achieves 19.63, 20.17, and 20.42\,dB PSNR
with COLMAP, DuSt3R, and MASt3R initialization,
respectively (Table~\ref{tab:combined_ablation}).
Under 2\% scaffold noise on Mip-NeRF~360 (8 views), EGSplat
degrades by 3.52~dB versus 5.15~dB for vanilla 3DGS, retaining a
4.29~dB advantage. The perturbation scale is expressed relative to the
scene bounding-box diagonal (Table~\ref{tab:scaffold_noise}). In the
separate 12-view MASt3R camera-sampling study, clustering cameras in a
single hemisphere reduces PSNR by 1.48~dB for EGSplat and 3.74~dB for
vanilla 3DGS relative to uniform sampling (Table~\ref{tab:ablation_camdist}).
Appendix~\ref{supp:quant} presents the four-view LLFF comparison (Fig.~\ref{fig:llff_low_parallax}).

\section{Limitations}
\label{sec:limitations}
The scaffold supplies both the depth test for visibility and the
positional references for refinement. Errors in the scaffold or camera
poses can therefore affect which views support a primitive and where
its center is stabilized. Narrow baselines provide little parallax, and
the baseline-to-depth factor downweights distant primitives.
Because support is normalized over the current Gaussian population,
a high relative score alone does not establish geometric correctness.
The held-out image metrics measure rendering quality. The LLFF examples
illustrate visual stability under limited parallax.

\section{Conclusion}
\label{sec:conclusion}
We presented EGSplat, a framework that uses primitive-level
multiview evidence to stabilize sparse-view 3DGS optimization.
The proposed Angular Support Score balances photometric
geometry updates with scaffold-based positional stabilization,
allowing well-supported primitives to adapt while constraining
weakly supported geometry. The same support signal guides
densification, pruning, and fixed-topology opacity refinement,
while appearance remains adaptive. Experiments across multiple
sparse-view benchmarks demonstrate improved reconstruction
quality and fewer off-trajectory artifacts.

\section*{LLM Usage Statement}
The authors used Google (Gemini) solely to improve
the manuscript's clarity and grammar. All suggestions were
reviewed and refined by the authors. The research contributions,
experimental design, analysis, and conclusions remain
entirely the authors' original work.

{\small\raggedright\setlength{\bibsep}{1pt plus .2pt}
\bibliographystyle{ieeenat_fullname}
\bibliography{refrences}
}

\flushcolsend
\clearpage
\onecolumn
\raggedbottom
{\centering\Large\bfseries Appendix\par}
\appendix
\counterwithin{figure}{section}
\counterwithin{table}{section}
\counterwithin{equation}{section}
\counterwithin{algocf}{section}
\renewcommand{\theHfigure}{supp.\thesection.\arabic{figure}}
\renewcommand{\theHtable}{supp.\thesection.\arabic{table}}
\renewcommand{\theHequation}{supp.\thesection.\arabic{equation}}
\providecommand{\theHalgocf}{}
\renewcommand{\theHalgocf}{supp.\thesection.\arabic{algocf}}
\section{Implementation Details}
\label{supp:implementation}
Table~\ref{tab:hyperparams} collects the settings used in
Secs.~\ref{sec:method} and~\ref{implementation}. Algorithm~\ref{alg:optimization}
specifies the cached evidence state, child initialization, and the
order of the photometric and explicit correction steps.
We use $\epsilon_s=10^{-8}$ for numerical stability and $\tau_{\mathrm{grad}}=0.0002$ for densification. Splitting uses a covariance shrink factor $\rho=0.8$.

\noindent\begin{minipage}[t]{.51\linewidth}\vspace{0pt}
\begin{algorithm}[H]
\caption{EGSplat: Evidence-Guided Optimization}
\label{alg:optimization}
\SetAlgoLined
\small
\KwIn{Images $\mathcal I$, cameras $\mathcal C$, scaffold $P_{\mathrm{init}}$}
\KwOut{Optimized Gaussians $G$}
$G\leftarrow\mathrm{Seed}(P_{\mathrm{init}})$; $\mu_k^0\leftarrow\mu_k$\;
$(s,\eta,\tau_l,\tau_m)\leftarrow\mathrm{EvidenceState}(G,\mathcal C,P_{\mathrm{init}})$\;
$\bar{s}\leftarrow s$\;
\For{$t=1$ \KwTo $T$}{
 \If{$t\bmod T_{\mathrm{supp}}=0$}{
  $(s,\eta,\tau_l,\tau_m)\leftarrow\mathrm{EvidenceState}(G,\mathcal C,P_{\mathrm{init}})$\;
  $\bar{s}\leftarrow\rho_{\mathrm{EMA}}\bar{s}+(1-\rho_{\mathrm{EMA}})s$\;
 }
 $\mathcal L_{\mathrm{photo}}\leftarrow\mathcal L_{\mathrm{photo}}^{\mathrm{3DGS}}(G,\mathcal I)$\;
 $G\leftarrow\mathrm{PostAdamGeoUpdate}$\allowbreak
 $(G,\mathcal L_{\mathrm{photo}},\eta,\mu^0,\lambda_{\mathrm{prior}},\beta,\kappa)$\;
 $G\leftarrow\mathrm{UngatedAppearanceUpdate}$%
 $(G,\mathcal L_{\mathrm{photo}})$\;
 \If{$t<T-T_{\mathrm{refine}}\land t\bmod T_{\mathrm{topo}}=0$}{
  $\mathcal K_g\leftarrow\{k:\|\nabla_\mu^{(k)}\|_2>\tau_{\mathrm{grad}}\land s_k>\tau_m\}$\;
  $G\leftarrow\mathrm{SplitClone}(G,\mathcal K_g)$\;
  $\mathrm{InheritParentState}(\mu^0,s,\bar{s},\eta)$\;
  $G\leftarrow\mathrm{Prune}(G,\{k:\alpha_k<\tau_\alpha\land s_k\le\tau_l\})$\;
 }
 \If{$t\ge T-T_{\mathrm{refine}}\land t\bmod T_{\mathrm{supp}}=0$}{
  $\alpha_k\leftarrow\alpha_k[\epsilon_\alpha+(1-\epsilon_\alpha)\bar{s}_k]^{\gamma_\alpha}\quad\forall k$\;
 }
}
\end{algorithm}
\end{minipage}\hfill\begin{minipage}[t]{.455\linewidth}\vspace{0pt}
\begin{table}[H]
\centering
\caption{Principal hyperparameters used in EGSplat.}
\label{tab:hyperparams}
\small
\begin{tabularx}{\linewidth}{@{}>{\raggedright\arraybackslash}Xr@{}}
\toprule
\textbf{Parameter} & \textbf{Value}\\
\midrule
Total training iterations $T$ & 30,000\\
Support refresh interval $T_{\mathrm{supp}}$ & 500\\
Topology update interval $T_{\mathrm{topo}}$ & 100\\
Adaptive support thresholds $\tau_{\mathrm{low}}/\tau_{\mathrm{mid}}$ & 20th / 50th percentiles\\
Positional prior weight $\lambda_{\mathrm{prior}}$ & 0.1\\
Anisotropy weight $\beta$ & 0.1\\
Anisotropy threshold $\kappa$ & 4.0\\
Fixed-topology refinement iterations $T_{\mathrm{refine}}$ & 3,000\\
\bottomrule
\end{tabularx}
\end{table}
\end{minipage}\par

\section{Additional Ablation Studies}
\label{supp:ablations}

\subsection{Factorial Component Ablation}

\begin{table}[H]
\centering
\caption{\textbf{Additional controlled ablations on Mip-NeRF 360.}
(a) Factorial component ablation under 4- and 8-view settings.
(b) Support-score design and geometric conditioning under
12 views. Results are averaged over Garden, Kitchen, and
Bonsai using three seeds.}
\label{tab:supp_factorial_score}
\small
\setlength{\tabcolsep}{5pt}
\renewcommand{\arraystretch}{1.08}

\begin{tabularx}{\textwidth}{@{}>{\raggedright\arraybackslash}X
  *{6}{>{\raggedleft\arraybackslash}p{.075\textwidth}}@{}}
\toprule
\multicolumn{7}{@{}l}{
\textbf{(a) Factorial component ablation}} \\
\midrule
\multirow{2}{*}{\textbf{Configuration}}
& \multicolumn{3}{c}{\textbf{4 Views}}
& \multicolumn{3}{c}{\textbf{8 Views}} \\
\cmidrule(lr){2-4}
\cmidrule(lr){5-7}
& PSNR$\uparrow$
& SSIM$\uparrow$
& LPIPS$\downarrow$
& PSNR$\uparrow$
& SSIM$\uparrow$
& LPIPS$\downarrow$ \\
\midrule

Baseline
& 13.62 & 0.439 & 0.450
& 14.87 & 0.527 & 0.411 \\

Optimization components only
& 14.87 & 0.471 & 0.405
& 15.58 & 0.563 & 0.376 \\

Evidence-conditioned geometry only
& 15.63 & 0.487 & 0.385
& 16.43 & 0.591 & 0.458 \\

\rowcolor{gray!12}
\textbf{EGSplat (Ours)}
& \textbf{16.91} & \textbf{0.518} & \textbf{0.370}
& \textbf{17.53} & \textbf{0.613} & \textbf{0.323} \\

\bottomrule
\end{tabularx}
\end{table}

\begin{table}[H]
\centering
\small
\setlength{\tabcolsep}{5pt}
\begin{tabularx}{\textwidth}{@{}>{\raggedright\arraybackslash}X
  *{3}{>{\raggedleft\arraybackslash}p{.075\textwidth}}@{}}
\toprule
\multicolumn{4}{@{}l}{
\textbf{(b) Support-score design and conditioning
scope (12 Views, MASt3R scaffold)}} \\
\midrule
\textbf{Configuration}
& PSNR$\uparrow$
& SSIM$\uparrow$
& LPIPS$\downarrow$ \\
\midrule

Without baseline-to-depth factor
& 19.66 & 0.706 & 0.307 \\

Strict isotropy ($\kappa=1$)
& 19.52 & 0.698 & 0.318 \\

Geometry + appearance gating
& 19.74 & 0.713 & 0.298 \\

\rowcolor{gray!12}
\textbf{Full design ($\kappa=4$)}
& \textbf{20.42}
& \textbf{0.752}
& \textbf{0.258} \\

\bottomrule
\end{tabularx}

\end{table}

Table~\ref{tab:supp_factorial_score} examines the interaction between
evidence-conditioned geometric refinement and the additional optimization
components, including decoupled updates to geometry and appearance and bounded
anisotropy regularization. The factorial design evaluates these components
individually and in combination, allowing their contributions and
interaction to be assessed under the same setting. All configurations use
identical MASt3R scaffolds, data splits, training budgets, and evaluation
cameras.

The eight-view geometry-only configuration improves PSNR and SSIM over
the baseline while increasing LPIPS from 0.411 to 0.458. The full
configuration gives the lowest LPIPS among the four reported settings.

\subsection{Qualitative Component Ablation}
\begin{figure}[H]
    \centering
    \includegraphics[width=\linewidth]{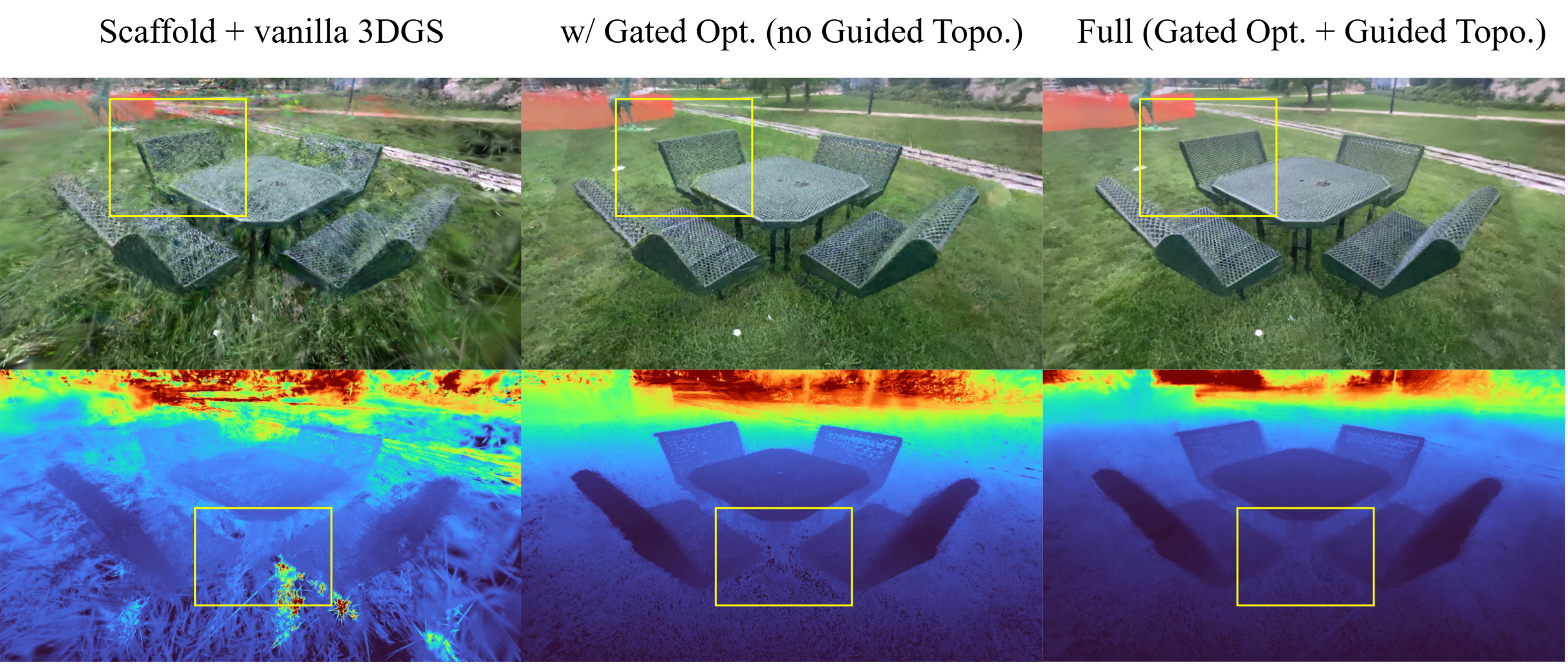}

\caption{\textbf{Qualitative ablation on geometric stability.}
The baseline exhibits billboard-like artifacts and geometric
distortions. Evidence-conditioned prior--data refinement
improves geometric stability but leaves residual floaters.
The full EGSplat framework further combines evidence-guided
topology adaptation with support-aware opacity refinement,
suppressing unsupported primitives and reducing visible
artifacts.}
    \label{fig:ablation_qual}
\end{figure}

Figure~\ref{fig:ablation_qual} illustrates the progression from the
baseline to evidence-conditioned refinement and the full method. The
highlighted regions show the changes in rendered appearance and depth.

\subsection{Score Design and Geometric Conditioning Scope}

Table~\ref{tab:supp_factorial_score} evaluates the support-score design
and geometric conditioning scope under the 12-view protocol. The variants
test the contribution of baseline-to-depth normalization, bounded
anisotropy, and geometry-only evidence conditioning. Results are averaged
over Garden, Kitchen, and Bonsai using three random seeds.

\Needspace{4\baselineskip}
\subsection{Controlled Evidence-Gate Assignment}
\label{supp:gate_controls}

We further evaluate whether reconstruction improvements
arise from spatially aligned angular evidence rather
than non-specific optimization damping. All configurations
use the same MASt3R initialization, 12 training views,
training budget, and optimization settings on Mip-NeRF~360
(Table~\ref{tab:causality_ablation}).

\paragraph{Dynamic Mean Gating.}
At each support refresh, the uniform gate is computed as
\begin{equation}
\bar{\eta}_t =
\begin{cases}
\displaystyle
\frac{1}{|\mathcal{K}_{\mathrm{valid}}|}
\sum_{k \in \mathcal{K}_{\mathrm{valid}}}
\eta_k^{(t)},
& |\mathcal{K}_{\mathrm{valid}}| > 0, \\[6pt]
0,
& |\mathcal{K}_{\mathrm{valid}}| = 0.
\end{cases}
\end{equation}
All valid primitives receive this coefficient for
photometric step scaling and positional regularization.
When no valid primitives exist, the uniform gate is set
to zero, consistent with the evidence-coefficient fallback.
Support-aware topology and opacity refinement retain
their original evidence assignments.

\paragraph{Geometry-Only Shuffling.}
At each support refresh, a random permutation $\pi$
is sampled over valid primitives. The geometric
refinement gate is replaced by $\eta_{\pi(k)}$,
while support-aware densification, pruning, and
opacity refinement retain their original assignments.
This preserves the gate distribution while disrupting
its spatial correspondence with geometry.

\paragraph{Full Support-State Shuffling.}
We additionally permute the complete support state
$(s_k,\bar{s}_k,\eta_k)$ consistently across geometry
refinement, densification, pruning, and opacity
annealing. A common permutation is used across these
operations at each refresh to preserve internal
consistency while disrupting spatial evidence alignment.

\begin{table}[H]
\centering
\caption{\textbf{Spatial evidence-assignment ablation.}
Results on Mip-NeRF~360 with 12 input views. Dynamic mean gating, geometry-only gate
shuffling, and full support-state shuffling assess the
importance of primitive-specific geometric support.}

\label{tab:causality_ablation}
\small
\setlength{\tabcolsep}{5pt}
\begin{tabularx}{\textwidth}{@{}l>{\raggedright\arraybackslash}X
  *{4}{>{\raggedleft\arraybackslash}p{.08\textwidth}}@{}}
\toprule
\textbf{Configuration} & \textbf{Gating Control Scope} & \textbf{PSNR}$\uparrow$ & \textbf{SSIM}$\uparrow$ & \textbf{LPIPS}$\downarrow$ & \textbf{$\Delta$PSNR} \\
\midrule
Unregularized 3DGS & Standard 3DGS (no evidence gating)  & 18.13 & 0.458 & 0.430 & $-2.29$ \\
Uniform Constant Gate & Dynamic Mean ($\eta_k = \bar{\eta}_t$) & 18.72 & 0.574 & 0.412 & $-1.70$ \\
Shuffled Geometry Gate Only & Permuted $\eta_{\pi(k)}$ (Refine Only) & 18.10 & 0.532 & 0.475 & $-2.32$ \\
Shuffled Support Tuple & Permuted $\pi(s_k, \bar{s}_k, \eta_k)$ (Full) & 17.65 & 0.508 & 0.518 & $-2.77$ \\
\rowcolor{gray!12}
\textbf{Angular Support (Ours)} & \textbf{Geometrically Aligned State} & \textbf{20.42} & \textbf{0.752} & \textbf{0.258} & \textbf{0.00} \\
\bottomrule
\end{tabularx}
\end{table}
Uniform gating achieves 18.72~dB PSNR, while shuffling
geometry-gating coefficients reduces performance from
20.42 to 18.10~dB. Shuffling the complete support state
further lowers PSNR to 17.65~dB. These results highlight
the importance of assigning multiview evidence to the
correct primitives rather than simply reducing
optimization updates.

\section{Robustness Analysis}
\label{app:robustness}

\subsection{Robustness to Camera Distribution}
\label{supp:camera_distribution}

We evaluate uniform, random, and clustered camera sampling
on Mip-NeRF~360 with 12 input views. All methods use
identical camera selections and MASt3R initialization.
Table~\ref{tab:ablation_camdist} shows that EGSplat exhibits
smaller performance degradation under limited viewpoint
coverage, particularly when cameras are clustered within
a single hemisphere.

\begin{table}[H]
\centering
\begin{minipage}{.52\linewidth}\centering
\caption{\textbf{Robustness to camera sampling on Mip-NeRF 360 (12 views).}
Both methods use the same MASt3R initialization.
$\Delta$ denotes the PSNR change relative to uniform sampling.}
\label{tab:ablation_camdist}
\small
\setlength{\tabcolsep}{5pt}
\renewcommand{\arraystretch}{1.1}
\resizebox{\linewidth}{!}{%
\begin{tabular}{@{}lcccc@{}}
\toprule
\multirow{2}{*}{\textbf{Sampling}}
& \multicolumn{2}{c}{\textbf{Vanilla 3DGS}}
& \multicolumn{2}{c}{\textbf{EGSplat}} \\
\cmidrule(lr){2-3}
\cmidrule(l){4-5}
& \textbf{PSNR}$\uparrow$ & $\boldsymbol{\Delta}$
& \textbf{PSNR}$\uparrow$ & $\boldsymbol{\Delta}$ \\
\midrule

Uniform (default)
& 18.13 & --
& \textbf{20.42} & -- \\

Random
& 16.84 & $-1.29$
& \textbf{19.85} & $\mathbf{-0.57}$ \\

Clustered (hemisphere)
& 14.39 & $-3.74$
& \textbf{18.94} & $\mathbf{-1.48}$ \\

\bottomrule
\end{tabular}%
}
\end{minipage}
\end{table}

\subsection{Scaffold Geometry Noise}
\label{supp:scaffold_noise}

We evaluate robustness to scaffold geometry errors by injecting
Gaussian perturbations at increasing noise levels. Table~\ref{tab:scaffold_noise}
reports reconstruction quality on Mip-NeRF~360 with 8 input views.
EGSplat consistently maintains higher reconstruction quality and
exhibits smaller PSNR degradation than vanilla 3DGS as the
perturbation magnitude increases.

\begin{table}[H]
\centering
\caption{\textbf{Robustness to scaffold geometry noise on
Mip-NeRF 360 (8 views).}
Gaussian perturbations are applied to the initial scaffold,
with $\sigma$ expressed as a percentage of the scene
bounding-box diagonal. Results are averaged over
\textit{Garden}, \textit{Kitchen}, and \textit{Bonsai}.
$\Delta$PSNR denotes the change in PSNR relative to
clean initialization; values closer to zero indicate
greater robustness.}
\label{tab:scaffold_noise}
\small
\setlength{\tabcolsep}{5pt}
\renewcommand{\arraystretch}{1.12}
\begin{tabular*}{\linewidth}{@{\extracolsep{\fill}}llrrrr@{}}
\toprule
\textbf{Noise}
& \textbf{Method}
& \textbf{PSNR}$\uparrow$
& \textbf{SSIM}$\uparrow$
& \textbf{LPIPS}$\downarrow$
& $\boldsymbol{\Delta}$\textbf{PSNR}$\uparrow$ \\
\midrule

\multirow{2}{*}{\textbf{0\%} (Clean)}
& Vanilla 3DGS
& 14.87 & 0.527 & 0.411 & 0.00 \\
& EGSplat (Ours)
& \textbf{17.53} & \textbf{0.613}
& \textbf{0.323} & 0.00 \\

\addlinespace[3pt]
\midrule

\multirow{2}{*}{\textbf{0.5\%}}
& Vanilla 3DGS
& 14.41 & 0.491 & 0.501 & $-0.46$ \\
& EGSplat (Ours)
& \textbf{17.12} & \textbf{0.578}
& \textbf{0.412} & $\mathbf{-0.41}$ \\

\addlinespace[3pt]
\midrule

\multirow{2}{*}{\textbf{1.0\%}}
& Vanilla 3DGS
& 12.49 & 0.437 & 0.583 & $-2.38$ \\
& EGSplat (Ours)
& \textbf{15.75} & \textbf{0.545}
& \textbf{0.461} & $\mathbf{-1.78}$ \\

\addlinespace[3pt]
\midrule

\multirow{2}{*}{\textbf{2.0\%}}
& Vanilla 3DGS
& 9.72 & 0.352 & 0.726 & $-5.15$ \\
& EGSplat (Ours)
& \textbf{14.01} & \textbf{0.488}
& \textbf{0.568} & $\mathbf{-3.52}$ \\

\bottomrule
\end{tabular*}
\end{table}

\noindent\begin{minipage}{\linewidth}
\section{Additional Qualitative Results}
\label{supp:quant}

\subsection{Low-Parallax LLFF Evaluation}
Figure~\ref{fig:llff_low_parallax} shows the four-view, forward-facing LLFF
comparison on Fern, Flower, and Fortress. The examples show fewer floaters
and less texture smearing under limited parallax.

   \par\smallskip\captionsetup{type=figure}\centering
   \includegraphics[width=\textwidth]{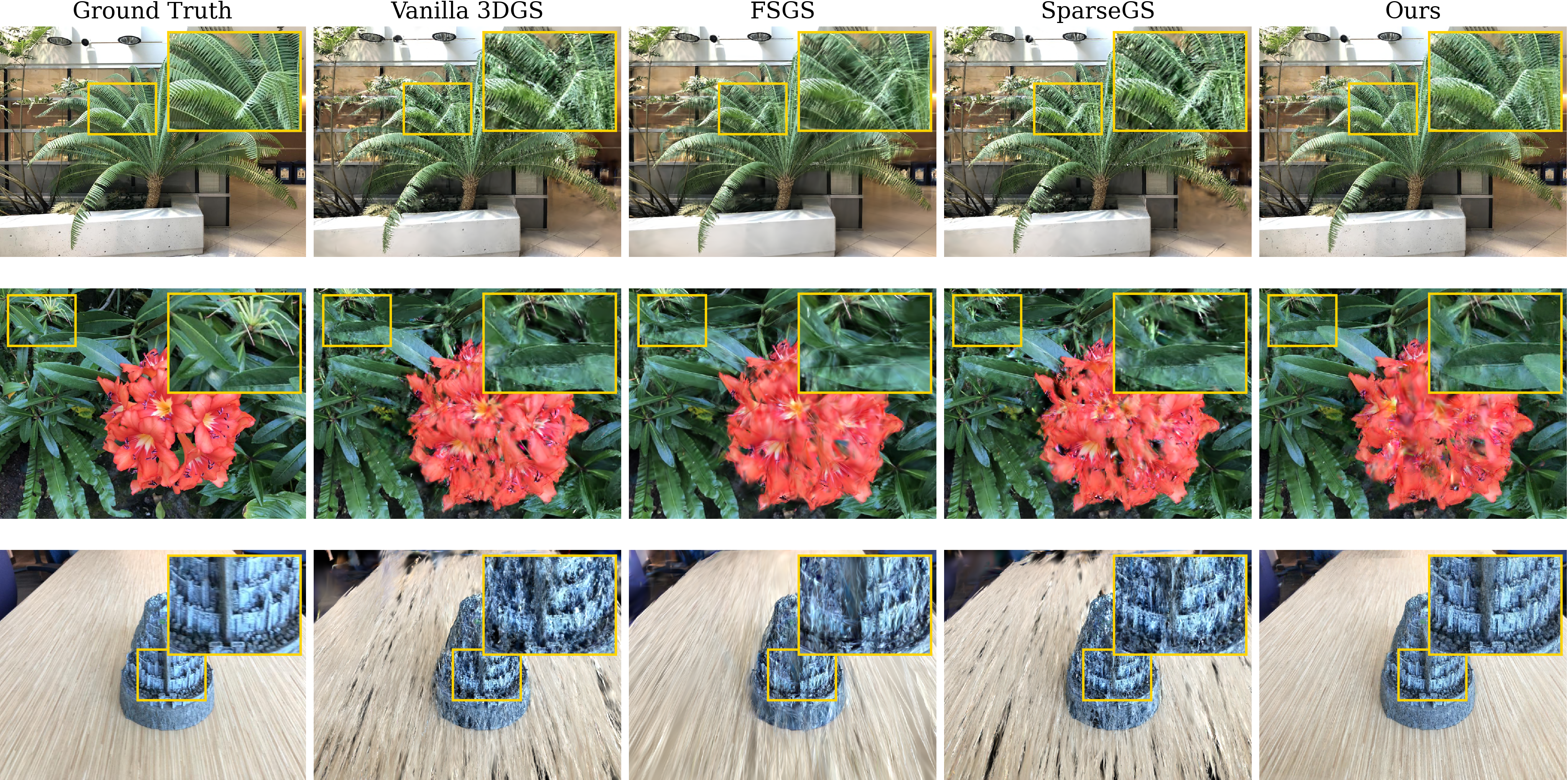}

\caption{\textbf{Qualitative comparison on low-parallax,
forward-facing LLFF scenes.}
Results are shown for Fern, Flower, and Fortress under
the controlled 4-view protocol, using matched training
and evaluation settings. Despite limited geometric
constraints from narrow camera baselines, EGSplat
reduces floaters and texture smearing while better
preserving scene structures compared with the evaluated
baselines. These observations suggest improved
reconstruction stability under limited parallax.}

 \label{fig:llff_low_parallax}

\end{minipage}\par

\par\addvspace{\textfloatsep}\noindent\begin{minipage}{\linewidth}
\subsection{Qualitative Comparison on Tanks and Temples}
\label{supp:tanks_qualitative}

Figure~\ref{fig:unified_qualitative_2} presents additional
qualitative comparisons on the Ignatius, Horse, and Barn
scenes using four training views. FSGS exhibits foreground
floaters and blurred surface boundaries, while CoR-GS
shows color bleeding around reflective and thin structures.
SparseGS produces planar stretching under larger viewpoint
changes, and NexusGS retains some background blur.
In comparison, EGSplat produces sharper structures and
fewer visible artifacts in the examples shown.

   \par\smallskip\captionsetup{type=figure}\centering
   \includegraphics[width=\textwidth]{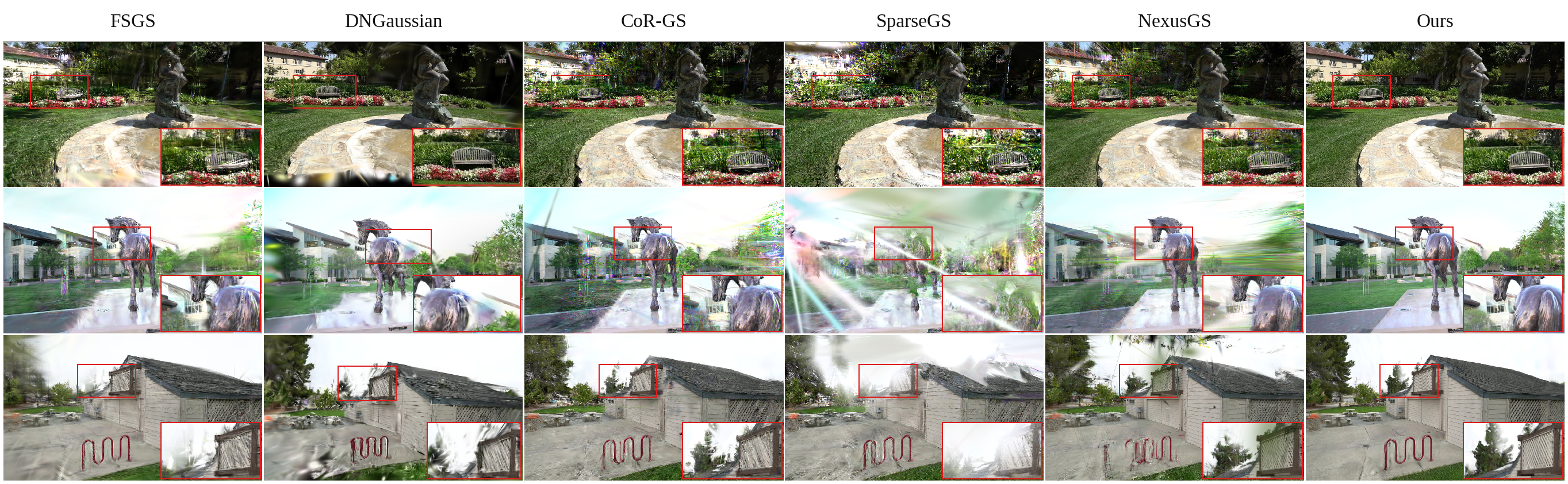}
 \caption{\textbf{Qualitative comparison on Tanks and Temples}
 with 4 training views across the Ignatius, Horse, and Barn scenes.
 FSGS~\cite{zhu2024fsgs} exhibits foreground floaters and blurred surface
 boundaries, while CoR-GS~\cite{zhang2024corgs} shows view-dependent
 color bleeding in reflective and thin structures. SparseGS
 ~\cite{xiong2025sparsegs} produces planar stretching under substantial
 viewpoint deviation, and NexusGS~\cite{zheng2025nexusgs} retains
 background blur despite improved structural coherence. Our method
 produces sharper structures and fewer visible artifacts in the examples
 shown.}
   \label{fig:unified_qualitative_2}

\end{minipage}\par

\end{document}